\documentclass{anthology-ch-arxiv}

\usepackage{graphicx}
\usepackage{siunitx}

\title{Nemotron 3.5 Embed and Rerank: Open State-of-the-Art Models for Multimodal and Multilingual Retrieval}
\author{
  Yauhen Babakhin, Jiarui Cai, Ronay Ak, Gabriel Moreira, Vinay Raman,\\
  Oliver Holworthy, Radek Osmulski, Bo Liu, Even Oldridge\\[0.4em]
}

\contactemails{%
  \href{mailto:ybabakhin@nvidia.com}{\nolinkurl{ybabakhin@nvidia.com}}
}
\date{October 2026}

\begin{document}

\maketitle

\begin{abstract}
We present Nemotron 3 Embed and Nemotron 3.5 Embed and Rerank, a family of open-weight retrieval models spanning multilingual text retrieval, visual document retrieval, and reranking. 
The family provides embedding and reranking models at 8B and 1B scales.
Nemotron 3 Embed establishes multilingual text representations through backbone adaptation and retrieval training. Nemotron 3.5 Embed extends these models to document images while preserving their text embeddings, allowing existing text indexes to be reused. 
Retrieval-aware pruning and knowledge distillation produce compact models that retain strong retrieval quality while reducing model size and inference cost. Nemotron 3.5 Rerank complements the embedding models with pointwise relevance scoring over text, image, and the combined modalities. 
We document the architectures, training data, and training procedures, and evaluate retrieval quality and serving efficiency across the family. 
The family achieves state-of-the-art results on RTEB, on ViDoRe v3 among single-vector retrieval models, and on the ViDoRe v3.1 reranking evaluation \textit{(leaderboard standing as of 11-30-2026)}. Experiments further show that adding reranking improves retrieval accuracy while reducing agent inference token usage. We release the model weights under licenses permitting commercial use, together with recipes for domain adaptation.

\begin{center}
  \href{https://huggingface.co/collections/nvidia/nemotron-35-retriever}{Model Collection on Hugging Face}
%  \quad / \quad
%  \href{https://github.com/NVIDIA-NeMo/Nemotron/tree/main/src/nemotron/recipes/embed}{Fine-tuning Recipes}
  \quad \quad
  [License \href{https://openmdw.ai/license/1-1/}{OpenMDW-1.1}]
\end{center}

\end{abstract}

\section{Introduction}
\label{sec:introduction}

\begin{figure*}[t]
    \centering
    \includegraphics[width=\textwidth]{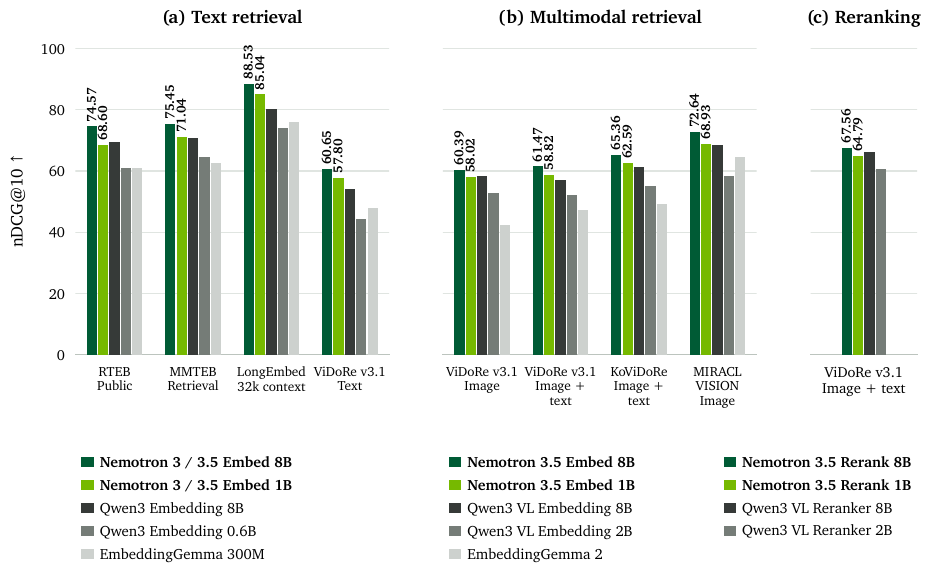}
    \caption{
        Text retrieval (a), multimodal retrieval (b), and reranking (c) accuracy, measured by nDCG@10 (higher is better). Reranking results are based on Nemotron 3.5 Embed 1B embeddings. ViDoRe v3.1 extends ViDoRe v3 by supporting document text extracted through OCR in addition to page images; see Section~\ref{sec:text_image_bench} for details.
    }
    \label{fig:benchmark-summary}
\end{figure*}

Retrieval is a core component of AI systems that rely on external knowledge, including retrieval-augmented generation~\cite{lewis2020retrieval} and autonomous agents~\cite{esfandiarpoor2026beyond}. In multi-step workflows, retrieved evidence informs both the final response and subsequent decisions: what to investigate, whether to search again, and when sufficient information has been gathered. Missing evidence can lead to additional searches, while irrelevant results consume context and require further inspection. Retrieval quality can therefore affect both task performance and the computation needed to complete a task.

Real-world document collections span languages and domains, with information distributed across text, tables, charts, and diagrams. Embedding models make these collections searchable by representing queries and documents as vectors, while rerankers jointly examine queries and retrieved candidates to refine their relevance rankings. Recent model families have advanced multilingual text embedding and reranking~\cite{qwen3-embed,jinaembeddingsv5text,nv-embed}, and extended retrieval to visually rich documents~\cite{colpali,jina-embeddings-v4}. Lightweight models such as EmbeddingGemma~\cite{vera2026embeddinggemma} have also demonstrated strong embedding performance at smaller model sizes. These advances motivate further work on retrieval models that combine broad coverage of document types, high retrieval quality, and efficient inference.

Developing a retrieval model family involves a sequence of choices: how to establish strong text representations, how to extend them to visual documents, and how to retain retrieval quality as model size is reduced. These choices connect model architecture, training data, supervision, and deployment requirements. We examine them throughout the report, tracing how the text models are extended to visual documents and compressed into smaller retrieval models.

In this report, we present \textbf{Nemotron 3 Embed and Nemotron 3.5 Embed and Rerank}, a family of open-weight retrieval models. Nemotron 3 Embed establishes the multilingual text retrieval foundation, which Nemotron 3.5 Embed extends to support document images. Nemotron~3.5~Rerank further improves retrieval accuracy by providing relevance scoring over text, image, and the combined modalities. The family includes 8B and 1B embedding and rerankers, providing options for different retrieval workloads and computational budgets.

This report describes the development of the model family and evaluates the resulting models across text retrieval, visual document retrieval, and reranking. Our main contributions are:
\begin{itemize}
    \item We document the backbone adaptation, training data construction, and retrieval training procedures used to establish multilingual text representations and extend them to multimodal retrieval and reranking.
    \item We report an incremental approach that  adds visual retrieval capabilities while preserving the
    corresponding text models' embeddings. This allows existing text
    indexes to be reused when introducing a multimodal embedding model.
    \item  We develop compact models through a novel retrieval-aware pruning followed by knowledge distillation, retaining strong retrieval performance while reducing model size and inference cost.
    \item We establish state-of-the-art results on RTEB~\cite{rteb2025} with Nemotron 3 Embed, on ViDoRe v3~\cite{Vidore-V3} among single-vector retrieval models with Nemotron 3.5 Embed, and on the ViDoRe v3.1~\cite{vidore31} reranking evaluation with Nemotron 3.5 Rerank (Leaderboard standings as of November 30, 2026). The family also achieves strong results across additional multilingual~\cite{miracl-vision, kovidore, mmteb}, long-document~\cite{zhu2024longembed}, and visual retrieval benchmarks~\cite{digitalcorpora}. Experiments further show that adding reranking improves retrieval accuracy while reducing agent inference token usage.
\end{itemize}

We release the model weights under licenses permitting commercial use, together with recipes for domain adaptation. These resources allow researchers and developers to evaluate, adapt, and deploy the models on their own infrastructure. Figure~\ref{fig:benchmark-summary} summarizes representative benchmark results, that demonstrate the  multimodal effectiveness of Nemotron 3/3.5 models when compared to embedding models of their size. 
%Detailed comparisons, serving measurements, and agent evaluations are presented in the following sections.

The following sections detail the model architectures (sec.~\ref{sec:model_families}), training procedures (sec.~\ref{sec:training_methodology}) and data (sec.~\ref{sec:datasets}), evaluations of retrieval quality, and downstream agent behavior (sec.~\ref{sec:evaluation}).

\section{Related Works}
\label{sec:related_works}

\subsection{Multilingual Text Embeddings}

The idea of converting a decoder-only LLM to an encoder model has led to high-performing dense text embedding models in different sizes, such as NV-\allowbreak Retriever~\cite{nv-retriever}, llama-\allowbreak embed-\allowbreak nemotron-\allowbreak 8b~\cite{llamaembednemotron8b}, Qwen3-\allowbreak Embedding~\cite{qwen3-embed}, jina-\allowbreak embeddings-\allowbreak v5-\allowbreak text~\cite{jinaembeddingsv5text}, and harrier-\allowbreak oss-\allowbreak v1~\cite{harrier-oss-v1}, which achieve strong results on benchmarks like the Massive Text Embedding Benchmark (MTEB)~\cite{mteb}, MMTEB~\cite{mmteb}, or RTEB~\cite{rteb2025}.

Beyond backbone selection and model scale, dense embedding models differ in their training objectives, architectural designs, and output representation format (single-vector or multi-vector). One architectural modification for adapting decoder-only LLMs to text embedding is to replace causal attention with bidirectional attention, allowing each token to incorporate information from both preceding and succeeding tokens during contrastive training~\cite{llamaembednemotron8b, nv-retriever}. 

Another direction moves beyond single-vector representations to multi-vector representations: late-interaction models, such as ColBERT~\cite{colbert} and Nemotron ColEmbed V2~\cite{nemoretriever-colembed-v2}, independently encode queries and documents into contextualized token-level embeddings. At retrieval time, the query--document relevance score is computed using the MaxSim operator~\cite{colbert}: for each query-token embedding, the maximum similarity score across all document-token embeddings is selected, and these maxima are summed across query tokens. This enables fine-grained token-level matching at the cost of increased storage and retrieval overhead compared with single-vector representations.

To balance model capacity and computational efficiency, mixture-of-experts (MoE) architectures have also been introduced for text embedding. These models activate only a subset of expert parameters for each input, enabling greater total parameter capacity without requiring all parameters to participate in every forward pass~\cite{nomic-embed-v2}. 

Knowledge distillation (KD) offers another approach to improving efficiency by transferring knowledge from high-capacity teacher models to compact student models~\cite{hinton2015distilling}. Standard formulations supervise this transfer by matching similarity distributions via Kullback–Leibler (KL) divergence, minimizing mean squared error (MSE) over representations, or leveraging contrastive objectives to align the student's semantic geometry with the teacher's. This allows compact embedding models~\cite{jinaembeddingsv5text, bge-m3, nemotron3embed1b} to retain competitive retrieval performance across standard benchmarks while substantially reducing memory footprint and inference latency.

Following this strategy, the \textbf{\textit{Nemotron-3-Embed-1B}} model was developed through structured pruning followed by knowledge distillation, resulting in a single-vector dense embedding model designed for efficient indexing and storage. To recover accuracy lost during compression, we distilled knowledge from the fine-tuned \textbf{\textit{Nemotron-3-Embed-8B}}~\cite{nemotron3embed8b} teacher model using a combination of cosine distance and mean squared error (MSE) losses over a multilingual retrieval data blend.

\subsection{Visual Document Retrieval and Reranking}

Enterprise documents combine text, tables, images, and complex page layouts, ranging from business reports and spreadsheets to scanned forms and visually rich presentations. Retrieving relevant information from these documents requires understanding both their textual content and visual structure. Conventional text-based retrieval pipelines often rely on document parsing, chunking, layout detection, and optical character recognition (OCR), which can be computationally expensive, introduce errors, or discard visual information. Image-based visual document retrieval (VDR) approaches encode pages directly from document images, preserving layout and graphical information. These approaches represent each page with either a single-vector embedding or multiple visual-token embeddings for late interaction~\cite{colpali}.

Multi-stage retrieval pipelines have been effective in balancing scalability to large corpora and retrieval accuracy. First, an embedding model~\cite{omni-embed-nemotron, llamanemotronembedvl1bv2, jina-embeddings-v4} maps textual queries and document page images into a shared representation space for efficient candidate retrieval. A multimodal reranker then jointly processes the query and candidate pages to refine their ordering based on textual content, spatial layout, and visual elements. In retrieval-augmented generation (RAG) pipelines, this refinement helps select relevant context for downstream generation.

Recent multimodal rerankers leverage vision-language models (VLMs) with different ranking strategies and relevance-scoring mechanisms to assess the relevance of visual content to a query. Pointwise methods~\cite{llamanemotronrerankvl1bv2, jinarerankerm0, qwen3vl} evaluate each query--candidate pair independently. Relevance scores may be produced by dedicated scoring heads applied to model representations~\cite{llamanemotronrerankvl1bv2, jinarerankerm0}, or derived from output-token logits or probabilities, such as those associated with ``Yes'' and ``No''~\cite{qwen3vl, MonoQwen}. Listwise methods instead process multiple candidates together to determine their relative ordering. Among them, ZipRerank~\cite{ziprank} ranks candidates by sorting their identifier-token logits at the first output position in descending order, whereas MM-R5~\cite{xu2025mmr5} generates relevance reasoning followed by an ordered list of candidate page identifiers.

Within this landscape, we introduce the \textbf{\textit{Nemotron 3.5 Retriever}}~\cite{nemotron35retriever} family of production-ready multimodal retrieval models for high-accuracy enterprise RAG and agentic retrieval pipelines. The family includes \textit{Nemotron-3.5} Embed and Rerank models in multiple sizes and variants for candidate retrieval and pointwise reranking, respectively. To deliver state-of-the-art 1B multimodal embedding and reranking models, we used knowledge distillation. The Nemotron-3.5-Embed-1B model shares the same language model as the Nemotron-3-Embed-1B model. Then the vision encoder and multimodal projector were distilled from the Nemotron-3.5-Embed-8B teacher model. The Nemotron-3.5-Rerank-1B model was distilled from the Nemotron-3.5-Rerank-8B teacher model (see details in the section~\ref{sec:training_methodology}).

\section{Model Families}
\label{sec:model_families}

Our models are derived from the Ministral 3 family of dense vision language models~\cite{liu2026ministral3}, which combine a decoder-only language transformer with a 410M-parameter, Pixtral-based vision encoder~\cite{agrawal2024pixtral12b} and a multimodal projector. We use the instruction-tuned checkpoints, which outperformed the corresponding base checkpoints in our preliminary experiments.

To adapt the language backbone for retrieval, we replace causal attention with bi-directional self-attention in every transformer layer. Each token can therefore attend to all other tokens in the input, allowing representations to incorporate context from the entire sequence. The resulting models operate as bi-directional encoders rather than autoregressive generators. During model training we didn't utilize LoRA~\cite{hu2022lora}, relying on the full fine-tuning. All released models support input sequences of up to 32,768 tokens, including visual tokens where applicable. Table~\ref{tab:model-family-summary} summarizes the models
described in this section.

\subsection{Nemotron 3 Embed: Text Embedding Models}

The Nemotron 3 Embed family comprises Nemotron-3-Embed-1B and Nemotron-3-Embed-8B. Both retain only the language component of Ministral 3, removing the vision encoder and multimodal projector. Nemotron-3-Embed-8B is initialized from Ministral-3-8B-Instruct-2512. Nemotron-3-Embed-1B is derived from Ministral-3-3B-Instruct-2512 through two rounds of pruning and distillation.

The models use a bi-encoder architecture: queries and documents are encoded independently using the same model. Given final-layer token representations we compute an embedding by taking global average pooling followed by $\ell_2$ normalization. The default output dimensionality is 2,048 for the 1B model and 4,096 for the 8B model. Smaller dimensionality can be obtained by slicing: retaining a leading subset of embedding dimensions and normalizing the resulting vector again.

Queries and documents use the following input templates:

\begin{tcblisting}{
  listing only,
  listing options={
    basicstyle=\ttfamily\small,
    columns=fullflexible,
    breaklines=true,
    aboveskip=0pt,
    belowskip=0pt
  },
  colback=nvidiagreen!8,
  colframe=nvidiagreen!40,
  boxrule=0.4pt,
  arc=0pt,
  left=8pt,
  right=8pt,
  top=2pt,
  bottom=2pt,
  before skip=4pt,
  after skip=4pt
}
query: {query_text}
\end{tcblisting}

\begin{tcblisting}{
  listing only,
  listing options={
    basicstyle=\ttfamily\small,
    columns=fullflexible,
    breaklines=true,
    aboveskip=0pt,
    belowskip=0pt
  },
  colback=nvidiagreen!8,
  colframe=nvidiagreen!40,
  boxrule=0.4pt,
  arc=0pt,
  left=8pt,
  right=8pt,
  top=2pt,
  bottom=2pt,
  before skip=4pt,
  after skip=4pt
}
passage: {document_text}
\end{tcblisting}

\subsection{Nemotron 3.5 Embed: Multimodal Embedding Models}

The Nemotron 3.5 Embed family comprises Nemotron-3.5-Embed-1B and Nemotron-3.5-Embed-8B. These models extend the corresponding Nemotron 3 Embed text encoders with a Pixtral-based vision encoder and a multimodal projector. The language component is initialized from the corresponding Nemotron 3 Embed model and remains frozen throughout multimodal training. Only the vision encoder and multimodal projector are updated.

Both 8B and 1B models accept text queries and documents containing text, an image, or a combination of image and text. Freezing the language component allowed us to keep the quality of the embedding models on text-only tasks, avoiding catastrophic forgetting. It also preserves the compatibility of text model's embeddings with visual embeddings, so that indexed text document embeddings from Nemotron 3 Embed can be reused when upgrading to Nemotron 3.5 Embed models of the same size.

Text inputs retain the \texttt{query: } and \texttt{passage: }
prefixes. For visual documents, the model processor inserts
the image content before the optional document text:

\begin{tcblisting}{
  listing only,
  listing options={
    basicstyle=\ttfamily\small,
    columns=fullflexible,
    breaklines=true,
    aboveskip=0pt,
    belowskip=0pt
  },
  colback=nvidiagreen!8,
  colframe=nvidiagreen!40,
  boxrule=0.4pt,
  arc=0pt,
  left=8pt,
  right=8pt,
  top=2pt,
  bottom=2pt,
  before skip=4pt,
  after skip=4pt
}
query: {query_text}
\end{tcblisting}

\begin{tcblisting}{
  listing only,
  listing options={
    basicstyle=\ttfamily\small,
    columns=fullflexible,
    breaklines=true,
    aboveskip=0pt,
    belowskip=0pt
  },
  colback=nvidiagreen!8,
  colframe=nvidiagreen!40,
  boxrule=0.4pt,
  arc=0pt,
  left=8pt,
  right=8pt,
  top=2pt,
  bottom=2pt,
  before skip=4pt,
  after skip=4pt
}
passage: [IMG] {optional_document_text}
\end{tcblisting}

Here, \texttt{[IMG]} denotes an image placeholder that the processor expands into visual tokens. Image-only documents omit the text, whereas text-only documents omit the image placeholder.

\subsection{Nemotron 3.5 Rerank: Multimodal Reranking}

The Nemotron 3.5 Rerank family comprises Nemotron-3.5-Rerank-1B and Nemotron-3.5-Rerank-8B. The 8B model is initialized from Ministral-3-8B-Instruct-2512, while the 1B model is initialized from Nemotron-3.5-Embed-1B. As the embedding models do not provide the reranking scoring layer, it is initialized randomly.

Unlike the embedding models, the reranker uses cross-encoder architecture to encode jointly each query-document pair. The query is textual, while the document may contain text, an image, or a combination of both. Bidirectional attention enables interactions between query tokens and document representations throughout the language backbone. Both models use a pointwise reranker architecture where each candidate document is scored independently. In the retrieval pipeline, scored candidates are reranked in descending order of their relevance scores.

Each model applies global average pooling to the final-layer representations of the joint input. A learned scoring linear head maps the pooled representation (2,048-dimensional for the 1B model and 4,096-dimensional for the 8B model) to a scalar relevance logit. The output is not a normalized probability, but rather a monotonically increasing score that can be used for ranking.

For text-only documents, the input template is:
%\begin{verbatim}
%query: {query_text}
%passage: {document_text}
%\end{verbatim}

\begin{tcblisting}{
  listing only,
  listing options={
    basicstyle=\ttfamily\small,
    columns=fullflexible,
    breaklines=true
  },
  colback=nvidiagreen!8,
  colframe=nvidiagreen!40,
  boxrule=0.4pt,
  arc=0pt,
  left=8pt,
  right=8pt,
  top=1pt,
  bottom=1pt
}
query: {query_text}
passage: {document_text}
\end{tcblisting}
For image or combined image-text documents, the image placeholder
precedes the query-document text:
%\begin{verbatim}
%[IMG] query: {query_text}
%passage: {optional_document_text}
%\end{verbatim}

\begin{tcblisting}{
  listing only,
  listing options={
    basicstyle=\ttfamily\small,
    columns=fullflexible,
    breaklines=true
  },
  colback=nvidiagreen!8,
  colframe=nvidiagreen!40,
  boxrule=0.4pt,
  arc=0pt,
  left=8pt,
  right=8pt,
  top=1pt,
  bottom=1pt
}
[IMG] query: {query_text}
passage: {optional_document_text}
\end{tcblisting}
The checkpoint processor expands the image placeholder into visual
tokens before the joint sequence is encoded.

\begin{table*}[t]
  \centering
  \small
  \setlength{\tabcolsep}{4pt}
  \begin{tabular}{ccccc}
    \toprule
    Model & Params
      & Vision
      & \shortstack{Output\\dimension}
      & \shortstack{Max input\\tokens} \\
    \midrule
    Nemotron-3-Embed-1B
      & 1.14B & No  & 2,048 & 32,768 \\
    Nemotron-3-Embed-8B
      & 7.95B & No  & 4,096 & 32,768 \\
    \midrule
    Nemotron-3.5-Embed-1B
      & 1.55B & Yes & 2,048 & 32,768 \\
    Nemotron-3.5-Embed-8B
      & 8.38B & Yes & 4,096 & 32,768 \\
    \midrule
    Nemotron-3.5-Rerank-1B
      & 1.55B & Yes & 1 & 32,768 \\
    Nemotron-3.5-Rerank-8B
      & 8.38B & Yes & 1 & 32,768 \\
    \bottomrule
  \end{tabular}
  \caption{
    Overview of the model families.
    Parameter counts are rounded totals, including the vision
    encoder, multimodal projector, and scoring head where present.
    All models use bidirectional attention.
    Embedding models use a bi-encoder architecture and produce
    $\ell_2$-normalized vectors; the listed dimensions are their
    default full output dimensions.
    Rerankers use a cross-encoder architecture and map the
    mean-pooled representation through a learned linear head
    to a single relevance logit.
  }
  \label{tab:model-family-summary}
\end{table*}

\section{Training Methodology}
\label{sec:training_methodology}

\begin{figure*}[t]
    \centering
    \includegraphics[width=\textwidth]
        {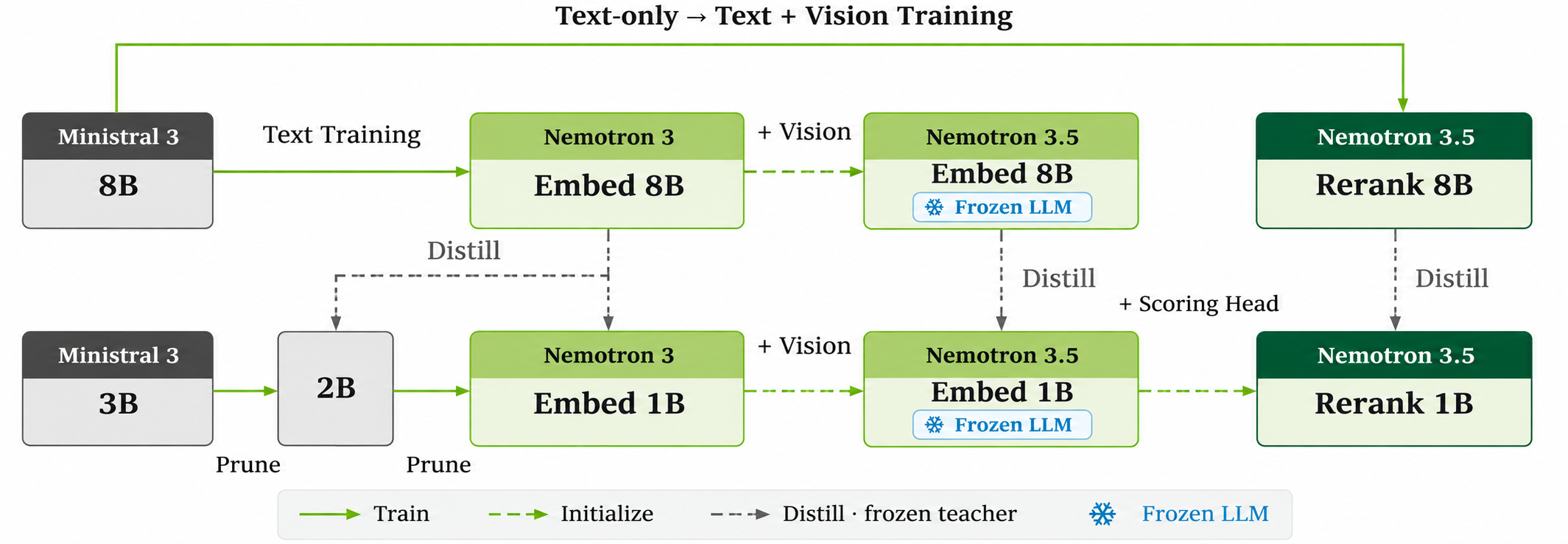}
    \caption{
        Overview of the model development and training paths. Nemotron 3 Embed provides the text embedding foundation for multimodal extension, with its 1B variant constructed through iterative pruning and distillation. Nemotron 3.5 Embed retains the corresponding frozen language backbones while acquiring visual retrieval capabilities. The 1B multimodal embedding and reranking models receive distillation supervision from their respective 8B teachers. Solid green arrows denote training or pruning, dashed green arrows denote initialization, and dashed gray arrows denote distillation. Snowflakes identify frozen language backbones.
    }
    \label{fig:training-overview}
\end{figure*}

Figure~\ref{fig:training-overview} summarizes the development of the embedding and reranking families. We first establish text retrieval capabilities and construct compact models through pruning and distillation. We then extend the text embedding models to visual documents while freezing their language backbones, and develop multimodal rerankers with teacher supervision for the 1B model.

\subsection{Nemotron 3 Embed}

We establish the text retrieval foundation of this family by training Nemotron-3-Embed-8B via contrastive learning. This model subsequently serves as the teacher for the pruning and distillation procedure used to construct Nemotron-3-Embed-1B.

\subsubsection{8B Teacher Training}

We initialize the language backbone from Ministral-3-8B-Instruct-2512 and adapt it into a bi-directional retrieval encoder, as described in Section~\ref{sec:model_families}. Queries and documents share the same encoder, and all model parameters are updated during training.

Following the contrastive training framework used for
llama-embed-nemotron-8b~\cite{llamaembednemotron8b}, we train the encoder to assign higher similarity to a query's relevant document than to negative documents. Let $E_\theta$ denote the normalized embedding function and define
\begin{equation}
    s_\theta(q,d)
    = E_\theta(q)^\top E_\theta(d).
\end{equation}
Because the embeddings are normalized, this dot product is the cosine similarity. For a batch of $B$ queries, each associated with a positive document $d_i^+$ and a candidate set $\mathcal{C}_i$, we minimize the InfoNCE loss~\cite{infonce}:
\begin{equation}
    \mathcal{L}_{\mathrm{embed}}
    =
    -\frac{1}{B}
    \sum_{i=1}^{B}
    \log
    \frac{
        \exp\!\left(s_\theta(q_i,d_i^+)/\tau\right)
    }{
        \sum_{d\in\mathcal{C}_i}
        \exp\!\left(s_\theta(q_i,d)/\tau\right)
    },
    \label{eq:embedding-contrastive-loss}
\end{equation}
where $\tau$ is the temperature. The candidate set contains the positive document and sampled negatives. The selected negatives are different for the two training stages, as described below.

\paragraph{Stage 1: Retrieval pretraining.}
The first stage adapts the instruction-tuned language backbone to bi-directional encoding and retrieval. We train on a broad multilingual mixture of query-document pairs derived from web, document, and code collections, including synthetically generated retrieval examples. Further details about the data sources and construction procedures are provided in Section~\ref{sec:datasets}.

For each query, we use one positive document, two sampled hard negatives, and in-batch negatives drawn from the documents associated with other queries in the batch. Together, these documents form the candidate set $\mathcal{C}_i$ in Equation~\ref{eq:embedding-contrastive-loss}. The hard-negative mining procedure is described in Section~\ref{subsec:hnm}.

\paragraph{Stage 2: Retrieval fine-tuning.}
We continue training on a multilingual mixture of retrieval datasets and synthetic examples. In this stage, we use one positive and four hard negative documents per query. The smaller learning rate and larger number of hard-negatives allowed further adaptation to the fine-tuning mixture. Representative pretraining and fine-tuning settings for Nemotron-3-Embed-8B are provided in Table~\ref{tab:text-embedding-training} in Appendix~\ref{app:training-hyperparameters}.

\subsubsection{1B Pruning and Distillation}
\label{subsec:embed-1b-distillation}

Nemotron-3-Embed-1B was developed through iterative pruning and distillation. We first applied our bi-directional adaptation recipe to the Ministral-3-3B-Instruct-2512 backbone to establish a 3B retriever. Using NVIDIA ModelOpt’s mcore\_minitron Neural Architecture Search (NAS) engine~\cite{nvidia-modelopt}, we prune this model to a 2B intermediate architecture and restore retrieval quality through distillation from an 8B teacher checkpoint. We then repeat the pruning and distillation procedure to obtain the final 1B model. Both distillation rounds use the same teacher and a combination of cosine distance and mean squared error (MSE) losses over a multilingual, in-domain retrieval data mixture.

\paragraph{Retrieval-aware NAS-based structured-pruning.} Conventional NAS-based structured-pruning pipelines developed for causal language models are not directly suited to bidirectional retrieval encoders. Causal calibration restricts the context available to each token, while language-modeling objectives do not measure preservation of the embedding geometry used for retrieval. To address these limitations, we develop a retrieval-aware NAS approach that collects calibration statistics under bidirectional self-attention and scores candidate architectures by their preservation of the parent model's pairwise similarity ordering.

We use separate data streams for estimating structural importance and scoring NAS candidates. The importance-calibration stream contains broad, in-distribution text and is used to collect activation statistics. The scoring-calibration stream contains examples representative of the downstream retrieval domain. NAS candidates are scored using the Spearman rank correlation between their pairwise cosine similarities and those of the parent model.

Specifically, for $n$ calibration texts, let $e_i^{(p)}$ and $e_i^{(c)}$ denote the parent and candidate embeddings of text $i$. We first form vectors containing the $m=n(n-1)/2$ unique pairwise cosine similarities:

\begin{equation}
    \mathbf{s}^{(M)}
    =
    \left[
        \frac{
            {\mathbf{e}_i^{(M)}}^\top \mathbf{e}_j^{(M)}
        }{
            \lVert \mathbf{e}_i^{(M)} \rVert_2
            \lVert \mathbf{e}_j^{(M)} \rVert_2
        }
    \right]_{i<j},
    \qquad M \in \{p,c\}.
\end{equation}
The candidate score is
\begin{equation}
    \rho_{\mathrm{rank}}
    =
    \operatorname{Spearman}
    \left(\mathbf{s}^{(p)}, \mathbf{s}^{(c)}\right),
\end{equation}
with average ranks assigned to ties. Higher scores indicate better preservation of the parent's pairwise similarity ordering. Because this comparison operates on similarities rather than embedding coordinates, it supports candidates with different embedding dimensions without truncation or projection.

Then in the first round of pruning, under the target parameter budget, NAS selected a width-pruned architecture that reduced the hidden size from 3072 to 2048 and the feed-forward-network (FFN) intermediate size from 9216 to 7168 while retaining all 26 transformer layers and 32 attention heads. We then distilled this 2B intermediate model before proceeding to the second pruning round. In the next round, NAS searched over hidden size, FFN dimension, layer count, and attention-head count under a parameter budget, with \texttt{embedding\_rank} selecting the final candidate. The selected architecture retained a hidden size of 2048 and 24 attention heads, reduced the FFN dimension from 7168 to 6144 and the number of layers from 26 to 16, and used 8 key--value heads with a head dimension of 128, resulting in a 1.14B-parameter model. We again applied distillation to recover retrieval quality after pruning.

For both distillation rounds, we use a frozen Nemotron-3-Embed-8B teacher and combine cosine alignment with mean squared error (MSE) to align student and teacher
representations. Let $\mathbf{q}_i^S,\mathbf{d}_i^S$ and $\mathbf{q}_i^T,\mathbf{d}_i^T$ denote the pooled query and document embeddings produced by the student and teacher for training example $i$. A learned projection $\psi$ maps student embeddings into the teacher space, accommodating differences in embedding dimension. For a batch of \(B\) examples and teacher embedding dimension \(D_T\). The alignment losses are defined as follows:
\begin{equation}
    \mathcal{L}_{\mathrm{cos}}
    = \frac{1}{B}
      \sum_{i=1}^{B}
      \sum_{\mathbf{z}\in\{\mathbf{q},\mathbf{d}\}}
      \left[
      1-
      \frac{\psi(\mathbf{z}_i^S)^\top\mathbf{z}_i^T}
      {\lVert\psi(\mathbf{z}_i^S)\rVert_2\lVert\mathbf{z}_i^T\rVert_2}
      \right],
\end{equation}
\begin{equation}
    \mathcal{L}_{\mathrm{MSE}}
    = \frac{1}{BD_T}
     \sum_{i=1}^{B}
      \sum_{\mathbf{z}\in\{\mathbf{q},\mathbf{d}\}}
      \left\lVert\psi(\mathbf{z}_i^S)-\mathbf{z}_i^T\right\rVert_2^2,
\end{equation}
where the cosine term aligns embedding direction, while MSE penalizes coordinate-wise differences between projected student and teacher representations, constraining both direction and magnitude. We combine the losses as:

\begin{equation}
    \mathcal{L}
    = \lambda_{\mathrm{cos}}\mathcal{L}_{\mathrm{cos}}
    + \lambda_{\mathrm{MSE}}\mathcal{L}_{\mathrm{MSE}}
\end{equation}
where $\lambda_{\mathrm{cos}}=\lambda_{\mathrm{MSE}}=1$.

\subsection{Nemotron 3.5 Embed}

We extend the Nemotron 3 Embed models with visual document retrieval capabilities while preserving their text representations. The language component is initialized from the corresponding text embedding checkpoint and remains frozen throughout multimodal training. The visual components originate from the Ministral 3 family: a 410M-parameter, Pixtral-based vision encoder~\cite{agrawal2024pixtral12b} and a multimodal projector, as described in Section~\ref{sec:model_families}. Training adapts the visual components to the existing text embedding space. Consequently, Nemotron 3 Embed and Nemotron 3.5 Embed models of the same size can share a retrieval index, allowing previously computed text document embeddings to be reused.

We train Nemotron-3.5-Embed-8B using the contrastive objective in Equation~\ref{eq:embedding-contrastive-loss}. Queries remain textual, while positive and negative documents are represented by page images or combined image-text inputs. Gradients propagate through the frozen bi-directional language encoder to update the trainable visual components. Further details about the visual document data and hard-negative construction are provided in Section~\ref{sec:datasets}.

We explore both projector-only training, which keeps the vision encoder frozen, and joint training of the vision encoder and multimodal projector. Some runs begin with projector-only alignment and subsequently update both visual components. Variations in data mixtures, hyperparameters, and visual-component freezing produce complementary checkpoints for subsequent model merging. Table~\ref{tab:text-embedding-training} reports representative fine-tuning settings for Nemotron-3.5-Embed-8B.

For Nemotron-3.5-Embed-1B, we initialize the language component from Nemotron-3-Embed-1B and further distill visual retrieval capabilities from the Nemotron-3.5-Embed-8B teacher model using techniques similar to those described in Section~\ref{subsec:embed-1b-distillation}. The student language component remains frozen during distillation, preserving compatibility with the corresponding text embedding model.

\subsection{Nemotron 3.5 Rerank}

We train the Nemotron 3.5 Rerank family to jointly encode textual queries and candidate documents containing text, images, or both. The 8B model establishes multimodal ranking capabilities and subsequently provides supervision for distilling the 1B reranker.

\subsubsection{8B Teacher Training}

We initialize Nemotron-3.5-Rerank-8B from Ministral-3-8B-Instruct-2512 and adapt it into a bidirectional cross-encoder with a scalar relevance-scoring head, as described in Section~\ref{sec:model_families}. Each query-document pair is encoded independently, while the training objective compares the scores of positive and negative documents associated with the same query.

For a query $q_i$, let $\mathcal{C}_i$ contain a labeled positive document $d_i^+$ and sampled hard negatives. The cross-encoder produces a scalar relevance score $f_\theta(q_i,d)$ for each candidate. We optimize supervised listwise cross-entropy:
\begin{equation}
    \mathcal{L}_{\mathrm{ce}}
    =
    -\frac{1}{B}
    \sum_{i=1}^{B}
    \log
    \frac{
        \exp\!\left(f_\theta(q_i,d_i^+)/\tau_r\right)
    }{
        \sum_{d\in\mathcal{C}_i}
        \exp\!\left(f_\theta(q_i,d)/\tau_r\right)
    },
    \label{eq:reranker-supervised-loss}
\end{equation}
where $B$ is the number of query groups and $\tau_r$ controls the temperature of the candidate-score distribution.

\subsubsection{1B Distillation}

To develop a strong and efficient 1B reranker, we follow the knowledge distillation paradigm to transfer ranking capabilities from our state-of-the-art Nemotron-3.5-Rerank-8B teacher. We train the 1B cross-encoder using a weighted sum of KL divergence and supervised listwise cross-entropy losses. For each query, the student and frozen teacher score the same candidate passages: the KL term aligns the student’s probability distribution over candidates with the teacher’s soft target distribution, while the cross-entropy term encourages the student to rank the labeled positive above the negatives. 

For a query $q$ and a list of candidate documents
$\mathcal{D}_q=\{d_1,d_2,\ldots,d_k\}$, let
$\mathbf{s}=[f_S(q,d_j)]_{j=1}^{k}$ and
$\mathbf{t}=[f_T(q,d_j)]_{j=1}^{k}$
denote the relevance scores computed from the student and teacher
rerankers, respectively. We train the student to match the frozen teacher's
distribution over candidates by minimizing
\begin{equation}
    \mathcal{L}_{\mathrm{KL}}
    = {\mathrm{KL}}\!\left(
        \operatorname{softmax}\!\left(\frac{\alpha\mathbf{t}}{\tau}\right)
        \,\middle\|\,
        \operatorname{softmax}\!\left(\frac{\mathbf{s}}{\tau}\right)
      \right),
\end{equation}
where $\tau$ is the distillation temperature and $\alpha$ scales
the teacher scores.

The overall training loss is defined as
\begin{equation}
    \mathcal{L}
    = c\,\lambda_{\mathrm{KL}}\mathcal{L}_{\mathrm{KL}}
    + \lambda_{\mathrm{ce}}\mathcal{L}_{\mathrm{ce}},
\end{equation}
where $\lambda_{\mathrm{KL}}$ and $\lambda_{\mathrm{ce}}$ are loss weights and the factor $c$ compensates for the effect of the distillation temperature on the KL gradient scale. Our final recipe used $\lambda_{\mathrm{KL}}=0.8$ and $\lambda_{\mathrm{ce}}=0.2$ weights,  and ${\mathrm{alpha}}=0.2$ based on the results of our experiments.

\subsubsection{Multi-stage Training}

The Nemotron-3.5-Rerank 1B and 8B models are trained in two-stages. 

\paragraph{Stage 1: Text modality training.} We first train the language backbone and scoring head on multilingual text retrieval mixtures while keeping the vision encoder and multimodal projector frozen. Training examples contain a query, a relevant document, and sampled hard negatives.

\paragraph{Stage 2: Multimodal adaptation.} We extend the text-trained rerankers to visual documents using page images and, where available, associated OCR-extracted text. The ranking objective remains unchanged, with a multimodal training configuration consisting of one positive document and sampled hard negatives per query. Details about the data and negative construction are provided in Section~\ref{sec:datasets}.

Representative pretraining and fine-tuning settings for Nemotron-3.5-Rerank-8B are provided in Table~\ref{tab:text-embedding-training}.

\subsection{Checkpoint Selection and Model Merging}

We evaluate candidate checkpoints and their merged combinations across text-only, image-only, and combined image-text settings, seeking complementary improvements across domains and modalities. To obtain diverse components, we vary data mixtures and training hyperparameters. We also vary which components are frozen during training, including projector-only adaptation and joint visual component training. Distilled models additionally benefit from variations in teacher checkpoints.

We combine compatible checkpoints in parameter space, following the general approach of consolidating multiple fine-tuned models into a single model~\cite{model-merge-2022}. Specifically, we use the tensor-wise weighted Karcher spherical mean~\cite{karcher1977riemannian}. For each parameter tensor, we compute the spherical mean of the normalized component directions and rescale it by the weighted arithmetic mean of their original norms. The mean direction is refined iteratively using spherical logarithmic and exponential maps, with at most 10 iterations and a tangent-update tolerance of $10^{-5}$. Merging is performed in FP32 before restoring the checkpoint BF16 precision.

The resulting checkpoint retains the architecture and parameter count of an individual component, requiring no additional model evaluations at inference.

\section{Datasets}
\label{sec:datasets}
Our training data combines existing datasets with synthetically generated examples across two modalities: text and visual documents. The text data provides supervision for multilingual retrieval, including general-purpose search, domain-specific question answering, and code retrieval. The visual document data extends this coverage to document pages containing text, tables, charts, and other graphical content. We describe the sources for each modality below, followed by the synthetic data generation procedures. We use only the training splits where predefined splits are available. All data sources are reviewed for applicable access and licensing requirements.

\subsection{Text Data}
The text corpus contains 51.13M training examples drawn from public datasets, web and document collections, and synthetic data. The mixtures used for the embedding models, compact-model distillation, and reranker training draw on these sources, with their composition depending on the training stage.

Existing sources cover a range of languages, domains, and retrieval tasks. General question-answering and retrieval datasets include Natural Questions~\cite{nq}, SQuAD~\cite{squad}, HotpotQA~\cite{hotpotqa}, and Stack Exchange~\cite{stack-exchage}, while MIRACL~\cite{miracl}, MLQA~\cite{mlqa}, and MLDR~\cite{bge-m3} provide multilingual, cross-lingual, and long-document supervision. Domain-specific sources include financial question answering, such as FinQA~\cite{finqa} and TAT-QA~\cite{tatqa}, and biomedical question answering, such as PubMedQA~\cite{pubmedqa} and MedQuAD~\cite{medquad}. Code-related data includes CoIR collections~\cite{coir} and SWE-bench~\cite{swebench}. The text embedding training data also draws on collections such as Wikipedia~\cite{wikidump}, CCNews~\cite{ccnews}, and S2ORC~\cite{s2orc}.

We supplement these sources with synthetic query--document pairs to expand the available retrieval supervision. These examples include queries generated from existing documents as well as fully generated text pairs, as described in Section~\ref{subsec:sdg}.

\subsection{Visual Document Data}
The visual document corpus contains 6.15M training examples with document images, either alone or accompanied by text. 
It supports retrieval over information conveyed through page content and layout, including tables, charts, infographics, and diagrams. Existing sources include ArxivQA~\cite{arxivqa}, ColPali-PDF~\cite{colpali}, InfoVQA~\cite{infovqa}, TAT-DQA~\cite{tatdqa}, Docmatix~\cite{docmatix}, docmatix-ir~\cite{docmatrix-ir}, and wiki-ss-nq~\cite{wikissnq}. Together, these datasets provide examples from scientific documents, financial reports, infographics, and other document collections. We combine them with synthetic retrieval examples derived from additional document sources, broadening the range of content available for multimodal training.

Each example associates a text query with a relevant document page. The document can be represented by its image or by combined image and text inputs. These sources support the development of both the multimodal embedding models and the reranker; their use in each training procedure is described in the corresponding model sections.

\subsection{Synthetic Data Generation}
\label{subsec:sdg}
We use synthetic data generation (SDG) to supplement existing supervision for both text and visual document retrieval. Our data construction follows two approaches: generating queries from existing source material and
generating complete text question--answer pairs.

For document-grounded generation, a language or vision-language model receives source content and produces queries associated with that content. Text sources provide passages or longer documents, while visual sources provide document pages containing textual and graphical information. Seed collections include FinePdfs~\cite{finepdfs}, CentralActs~\cite{centralacts}, MultiHiertt~\cite{multihiertt}, Digital Corpora~\cite{digitalcorpora}, BRIGHT~\cite{bright} and multilingual visual document collections~\cite{vdr}. This approach adds retrieval supervision to documents that do not already have associated queries.

\begin{wrapfigure}{r}{0.49\textwidth}
  \centering
  \vspace{-10pt}
  \includegraphics[width=\linewidth]
    {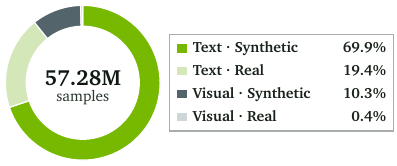}
  \caption{Training data composition by modality and source.}
  \label{fig:data-composition}
  \vspace{-8pt}
\end{wrapfigure}

We also generate complete question--answer pairs through model prompting, providing additional text pairs beyond those derived from fixed source documents. 

Generation uses models from the Nemotron, Qwen, Gemma,
gpt-oss, and Pixtral families, selected according to the source modality and generation task. The resulting synthetic examples are incorporated into the text and visual document mixtures used throughout model
development.

\subsection{Hard Negative Mining}
\label{subsec:hnm}
Contrastive learning trains retrieval models to assign higher scores to relevant documents than to negatives for the same query~\cite{infonce}. The choice of negatives is important: documents that are easily distinguished from the positive provide limited training signal, whereas hard negatives require the model to make finer-grained relevance distinctions.

Hard-negative mining identifies such examples by retrieving high-scoring documents that are not labeled as relevant to the query~\cite{xiong2020approximate}. However, relevance annotations may be incomplete, so these candidates can also include false negatives. Effective mining therefore requires selecting challenging examples while limiting the inclusion of unlabeled relevant documents.

We use the positive-aware hard negative mining method \textit{TopK-MarginPos}~\cite{nv-retriever} to select challenging negatives while reducing the risk of including false negatives. It consists of using a dense embedding model to retrieve from the corpus the top-k most similar documents to the query. The embedding model can be a pre-trained existing model or a preliminary checkpoint from the model being trained, in an iterative approach. We then filter candidates according to their similarity to the query relative to that of the labeled positive document. Specifically, a candidate document
$d^{-}$ is eligible as a negative only if
\begin{equation}
    s(q,d^{-}) < 0.95\,s(q,d^{+}),
\end{equation}
where $s$ denotes cosine similarity and $d^{+}$ is the labeled positive document. This threshold excludes candidates whose similarity approaches or exceeds that of the positive document.

For selected datasets, we additionally use a reranker to refine the mined negatives. The embedding model retrieves the top-20 candidates per query, and candidates that pass the positive-aware filter are reranked. We select the highest-scoring remaining candidates as hard negatives for training.

\section{Evaluation}
\label{sec:evaluation}

We evaluate the model family on multilingual text retrieval, visual document retrieval, reranking, and agentic retrieval. Unless otherwise specified, retrieval quality is measured by nDCG@10 and reported on a 0--100 scale.

\subsection{Text benchmarks}

Nemotron-3/3.5-Embed models were evaluated on established retrieval benchmarks: \linebreak[4]RTEB(beta)~\cite{rteb2025}, ViDoRe-V3~\cite{Vidore-V3} (text only modality), MMTEB~\cite{mmteb} and LongEmbed~\cite{zhu2024longembed}. Because the corresponding Nemotron 3 and 3.5 models preserve the same text embeddings, we report their text retrieval results jointly.

The Retrieval Embedding Benchmark (RTEB)~\cite{rteb2025} is designed to evaluate the retrieval accuracy of embedding models for real-world applications, with an emphasis on enterprise use cases. The RTEB(beta) leaderboard evaluates models across 30 tasks: 17 public and 13 private. Models are ranked using the Borda count method~\cite{mtebnew}, which awards points based on each model's relative performance on each task and aggregates these points across tasks. Our comparison reports mean nDCG@10 separately over the 17 public and 13 private tasks.

Table~\ref{tab:rteb-summary} shows that Nemotron Embed 8B achieves average nDCG@10 scores of 74.57 and 86.13, respectively, with the highest private-task average among the listed models. The compact 1B model achieves 68.60 on public tasks and 81.50 on private tasks; its private-task average exceeds those of the Qwen3 models evaluated, including the 8B variant. See Table~\ref{tab:rteb-per-task} in the Appendix for per-task results.

\begin{table}[htbp]
  \centering
  \footnotesize
  \setlength{\tabcolsep}{6pt}
  \renewcommand{\arraystretch}{1.18}
  \sisetup{
    table-format = 2.2,
    detect-weight = true
  }
  \begin{tabular}{@{} l r *{2}{S} @{}}
    \toprule
    Model & \# Params & {Avg. Public} & {Avg. Private} \\
    \midrule
    Nemotron-3/3.5-Embed-8B
      & 7.95B & 74.57 & \bfseries 86.13 \\
    Nemotron-3/3.5-Embed-1B
      & 1.14B & 68.60 & 81.50 \\
    \midrule
    Octen-Embedding-8B
      & 7.57B & \bfseries 75.36 & 81.57 \\
    voyage-4-large (2048, evolved prompts)
      & {--} & 74.61 & {--} \\
    voyage-4-large (2048)
      & {--} & 73.15 & 84.85 \\
    Qwen3-Embedding-8B
      & 7.57B & 69.37 & 78.38 \\
    Qwen3-Embedding-4B
      & 4.02B & 67.07 & 77.11 \\
    Qwen3-Embedding-0.6B
      & 596M & 61.04 & 71.17 \\
    EmbeddingGemma-300M
      & 308M & 60.92 & {--} \\
    \bottomrule
  \end{tabular}
  \caption{RTEB(beta) nDCG@10 scores averaged separately over
    17 public and 13 private tasks. Results combine leaderboard
    scores exported on November 30, 2026, with our evaluations
    of open-weight models on public tasks whose scores were unavailable on the leaderboard.
    A dash indicates unavailable information. \textbf{Bold} indicates the highest average among the listed models.}
  \label{tab:rteb-summary}
\end{table}

Table~\ref{tab:additional-benchmarks} extends the comparison to multilingual retrieval, text-based document retrieval, and long-context retrieval. ViDoRe v3.1 text-only results use the Mean (Public) scores reported on the leaderboard~\cite{vidore31} as of Nov 30, 2026; for models absent from the leaderboard, we evaluated them on the same public tasks. Nemotron Embed 8B achieves the highest average score among the listed models on all three benchmarks: 75.45 on MMTEB Retrieval, 60.65 on ViDoRe v3.1 text-only, and 88.53 on LongEmbed with a 32k tokens context window. The 1B model also performs strongly, exceeding the listed non-Nemotron models on ViDoRe v3.1 text-only and LongEmbed. These results indicate that its retrieval capabilities extend beyond the domains covered by RTEB.

\begin{table}[htbp]
  \centering
  \footnotesize
  \setlength{\tabcolsep}{6pt}
  \renewcommand{\arraystretch}{1.18}
  \sisetup{
    table-format = 2.2,
    detect-weight = true
  }

  \begin{tabular}{@{} l r *{3}{S} @{}}
    \toprule
    Model & \# Params
      & {\makecell{MMTEB\\Retrieval}}
      & {\makecell{ViDoRe v3.1\\Text-only}}
      & {LongEmbed} \\
    \midrule
    Nemotron-3/3.5-Embed-8B
      & 7.95B & \textbf{75.45} & \textbf{60.65}
      & \textbf{88.53} \\
    Nemotron-3/3.5-Embed-1B
      & 1.14B & 71.04 & 57.80 & 85.04 \\
    \midrule
    Octen-Embedding-8B
      & 7.57B & 71.61 & 52.98 & 78.00 \\
    Qwen3-Embedding-8B
      & 7.57B & 70.88 & 54.17 & 80.12 \\
    Qwen3-Embedding-4B
      & 4.02B & 69.60 & 51.37 & 80.93 \\
    Qwen3-Embedding-0.6B
      & 596M & 64.65 & 44.39 & 74.05 \\
    EmbeddingGemma-300M
      & 308M & 62.49 & 47.83 & 75.92 \\
    \bottomrule
  \end{tabular}
  \caption{Average nDCG@10 scores of open models on MMTEB Retrieval,
    ViDoRe v3.1 (public) text-only, and LongEmbed with a 32k context window.
    \textbf{Bold} indicates the highest reported score
    among the listed models.}
  \label{tab:additional-benchmarks}
\end{table}

\subsection{Text + Image benchmarks}
\label{sec:text_image_bench}
ViDoRe v3.1\footnote{\url{https://mteb-leaderboard.hf.space/benchmark/ViDoRe-v3.1}} is a visual document retrieval benchmark that includes enterprise documents spanning finance, industrial, computer science, pharmaceutical, and other professional domains. ViDoRe v3.1 is an extension of the ViDoRe v3 benchmark\cite{Vidore-V3}, that allows models to leverage not only the page image but also its text (obtained from OCR). 
It addresses a key challenge in production RAG systems: retrieving accurate information from complex, visually rich documents. The benchmark includes 10 challenging, real-world datasets across diverse industrial domains, with 8 publicly released and 2 kept private. It contains 26,000 pages in English and French and 3,099 queries translated into 6 languages. 

As presented in Table~\ref{tab:vidore_v31_lb}, we can see that our Nemotron 3.5 Embed 8B and 1B models are the leading single-vector models. In particular, Nemotron 3.5 Embed 1B reaches higher accuracy than much larger models like \textit{Qwen3-VL-Embedding-8B}.
%The Nemotron 3.5 family uses image+text modalities, and Nemotron 3 models use only text modality. Nemotron 3.5 models leverage the same LLM backbone from Nemotron 3 models of the same size, so the difference in their retrieval accuracy comes from the vision modality. For example, for the 8B model the vision modality improves the avg. nDCG@10 from \num{60.65} to \num{61.47}, and for the 1B model it goes from \num{57.80} to \num{58.82}.

\begin{table}[htbp]
  \centering
  \footnotesize
  \setlength{\tabcolsep}{2pt}
  \renewcommand{\arraystretch}{1.18}
  \sisetup{
    table-format = 2.2,
    detect-weight = true
  }

  \begin{tabular*}{\textwidth}{
    @{\extracolsep{\fill}}
     l *{9}{S}
    @{}
  }
    \toprule
    
    Model
    & {\makecell{Avg.\\Public}}
    & {\makecell{Comp.\\Science}}
    & {Energy}
    & {\makecell{Finance\\(en)}}
    & {\makecell{Finance\\(fr)}}
    & {HR}
    & {Industr.}
    & {Pharma.}
    & {Physics} \\
    \midrule

    Nemotron-3.5-Embed-8B
      & \bfseries 61.47
      & 77.64 & 68.43 & 63.95 & 47.60
      & 63.39 & 51.69 & 68.01 & 51.05 \\

    %Nemotron-3-Embed-8B
    %  & 60.65
     % & 77.06 & 67.17 & 62.27 & 47.21
    %  & 62.20 & 50.88 & 67.23 & 51.20 \\

    Nemotron-3.5-Embed-1B
      & 58.82
      & 75.52 & 65.74 & 62.34 & 44.60
      & 61.30 & 48.97 & 64.29 & 47.79 \\

    %Nemotron-3-Embed-1B
    %  & 57.80
    %  & 74.49 & 64.96 & 60.53 & 43.71
    %  & 59.74 & 47.41 & 63.31 & 48.28 \\

    \midrule

    Qwen3-VL-Embedding-8B
      & 57.03
      & 75.04 & 61.80 & 60.85 & 41.57
      & 58.19 & 46.17 & 63.65 & 48.95 \\

    %llama-nemotron-embed-vl-1b-v2
    %  & 52.57
    %  & 68.76 & 59.63 & 55.96 & 38.31
    %  & 52.76 & 37.24 & 61.58 & 46.35 \\

    % Verify the model name: identical to the preceding row.
    % The  results above are with use_image_modality=false. THis is with image modality. Let's keep only the highest result for simplicity
    llama-nemotron-embed-vl-1b-v2
     & 52.03
      & 70.57 & 58.19 & 55.89 & 35.95
      & 53.01 & 38.16 & 59.95 & 44.49 \\

     Qwen3-VL-Embedding-2B
      & 51.98
      & 72.08 & 57.41 & 54.92 & 32.40
      & 51.54 & 42.08 & 59.12 & 46.26 \\

     nomic-embed-multimodal-7b
      & 50.97
      & 69.13 & 57.79 & 50.74 & 36.89
      & 49.16 & 39.32 & 59.12 & 45.62 \\

    nomic-embed-multimodal-3b
       & 49.10
       & 67.40 & 55.80 & 48.86 & 33.56
       & 47.92 & 37.64 & 56.82 & 44.82 \\

     %EmbeddingGemma-300M
     %  & 47.83
     %  & 64.55 & 55.86 & 46.20 & 32.49
      % & 45.80 & 37.51 & 57.76 & 42.48 \\

     jina-embeddings-v5-omni-nano
       & 45.69
       & 65.64 & 50.16 & 47.60 & 25.45
       & 45.94 & 35.60 & 56.93 & 38.23 \\

    \bottomrule
  \end{tabular*}

  \caption{
    ViDoRe v3.1 leaderboard - Visual document  retrieval performance on ViDoRe v3.1 public datasets, measured by nDCG@10.
    Models are ordered by their public-dataset average;
    \textbf{bold} indicates the highest average among the listed models. We report in this table the multimodal models (excluding text-only models) submitted to the leaderboard that output a single vector for each query or page. Late-interaction models are excluded from this table, as it is well known that their deployment is challenging in a production environment, although their accuracy is higher than that of embedding models that output a single vector \cite{nemoretriever-colembed-v2}.
  }
  \label{tab:vidore_v31_lb}
\end{table}

We also evaluate retrieval accuracy of multimodal embedding models on multilingual visual document retrieval benchmarks: MIRACL-Vision\cite{miracl-vision}, Korean ViDoRe (KoViDoRe)\cite{kovidore} and Chinese ViDoRe (private). MIRACL-Vision corpus comprises screenshots of Wikipedia pages in 18 different languages, while the Korean and Chinese ViDoRe corpuses are composed of documents from those languages. As shown in Table~\ref{tab:multilingual_vdr}, we can see that Nemotron 3.5 Embed 8B and 1B are also state-of-the-art on multilingual visual document retrieval.

\begin{table}[htbp]
\centering
\footnotesize
\setlength{\tabcolsep}{6pt}
  \renewcommand{\arraystretch}{1.18}
  \sisetup{
    table-format = 2.2,
    detect-weight = true
  }

  \begin{tabular}{@{} l *{4}{S} @{}}
    \toprule
 Model
    & {Avg.}
    & {MIRACL-Vision}
    & {\makecell{Korean\\ViDoRe}}
    & {\makecell{Chinese\\ViDoRe}} \\
    \midrule
Nemotron-3.5-Embed-8B & \textbf{67.78} & 72.64        & 65.36        & 65.33   \\
Nemotron-3.5-Embed-1B & 65.19 & 68.93        & 62.59        & 64.06  \\
\midrule
Qwen3-VL-Embedding-8B      & 62.59 & 68.33        & 61.24        & 58.21   \\
Embedding-Gemma-2          & 55.83 & 64.66        & 49.15        & 53.67   \\
Qwen3-VL-Embedding-2B      & 55.07 & 58.42        & 55.00        & 51.80  \\  \bottomrule
\end{tabular}
\caption{Retrieval accuracy (nDCG@10) of multimodal embedding models on multilingual document retrieval benchmarks. Available modalities are used for retrieval - Korean ViDoRe and Chinese ViDoRe provide page image and text, MIRACL-Vision provide only images. \textbf{Bold} indicates the highest reported average score among the listed models.}
\label{tab:multilingual_vdr}
\end{table}

Vidore v3.1 Reranking\footnote{\url{https://mteb-leaderboard.hf.space/benchmark/ViDoRe-v3.1-reranking}} is a benchmark for visual document reranking. In retrieval pipelines, reranking is a second-stage after a retriever returns top-k candidates from a large corpus. In this benchmark, four retrievers are used to return candidates: \textit{BM25s} (sparse model), \textit{BGE-M3} (text embedding model), \textit{Qwen3-VL-Embedding-2B} and \textit{Nemotron-3.5-Embed-8B} (multimodal embedding models). The evaluated rerankers task is to rerank the top-50 candidates of each of those models and the nDCG@10 is averaged across the four retrievers. We can see in Table~\ref{tab:vidore_v31_reranking_lb} that Nemotron 3.5 Rerank 8B and 1B are state-of-the-art in visual/multimodal document reranking at their model size.

\begin{table}[htbp]
  \centering
  \footnotesize
  \setlength{\tabcolsep}{2pt}
  \renewcommand{\arraystretch}{1.18}
  \sisetup{
    table-format = 2.2,
    detect-weight = true
  }

  \begin{tabular*}{\textwidth}{
    @{\extracolsep{\fill}}
    l *{7}{S}
    @{}
  }
    \toprule
    & \multicolumn{3}{c}{Mean nDCG@10}
      & \multicolumn{4}{c}{First-stage retriever} \\
    \cmidrule(lr){2-4}
    \cmidrule(lr){5-8}

     Reranker
    & {All}
    & {Public}
    & {Private}
    & {BM25s}
    & {BGE-M3}
    & {\makecell{Qwen3-VL\\Embedding-2B}}
    & {\makecell{Nemotron-3.5\\Embed-8B}} \\
    \midrule

     Nemotron-3.5-Rerank-8B
      & \bfseries 60.49
      & 60.30 & 61.23
      & 47.34 & 60.94 & 65.90 & 67.76 \\

     Nemotron-3.5-Rerank-1B
      & 58.35
      & 58.18 & 59.05
      & 46.05 & 59.10 & 63.40 & 64.85 \\ \midrule

     Qwen3-VL-Reranker-8B
      & 59.17
      & 59.07 & 59.58
      & 46.57 & 59.64 & 64.40 & 66.06 \\

     KaLM-Reranker-V1-Large-R2
      & 56.23
      & 56.20 & 56.33
      & 44.64 & 57.26 & 60.95 & 62.06 \\

     Qwen3-VL-Reranker-2B
      & 55.14
      & 54.87 & 56.20
      & 44.18 & 55.89 & 59.79 & 60.70 \\

     llama-nemotron-rerank-vl-1b-v2
      & 53.72
      & 53.41 & 54.97
      & 43.64 & 54.58 & 58.06 & 58.61 \\

     KaLM-Reranker-V1-Small-R2
      & 52.97
      & 52.62 & 54.39
      & 43.01 & 54.17 & 56.88 & 57.85 \\

     KaLM-Reranker-V1-Nano-R2
      & 48.21
      & 47.62 & 50.58
      & 40.33 & 49.30 & 51.24 & 51.98 \\

     bge-reranker-v2-m3
      & 46.60
      & 45.74 & 50.00
      & 38.32 & 47.84 & 49.75 & 50.47 \\

    \midrule

     Baseline (no reranking)
       & 45.43
       & 45.19 & 46.39
       & 27.52 & 41.33 & 51.68 & 61.18 \\

    \bottomrule
  \end{tabular*}

  \caption{
    Reranking performance on ViDoRe v3.1, measured by
    nDCG@10. Each reranker reorders the top-50 candidates
    returned by each first-stage retriever. Vision-capable
    rerankers use combined image-text inputs.
    Mean scores aggregate results across the four retrievers
    over all, public, or private tasks.
    \textbf{Bold} indicates the highest overall mean among the listed
    models.
  }
  \label{tab:vidore_v31_reranking_lb}
\end{table}

In Table~\ref{tab:vdr_per_modality} we present an analysis of the retrieval accuracy of our Nemotron 3.5 Embed and Rerank models for the different document modalities: image, text and image+text. This analysis comprises public benchmarks - Vidore v3.1, KoViDore and DC10k (based on Digital Corpora~\cite{digitalcorpora})\footnote{\url{https://github.com/NVIDIA/NeMo-Retriever/blob/main/data/digital_corpora_10k_annotations_dataset_card.md} and \url{https://github.com/NVIDIA/NeMo-Retriever/blob/main/data/digital_corpora_10k_annotations.csv}} - and a private Chinese ViDoRe dataset. We can see that, in most cases, using image+text modalities leads to better accuracy. The text modality is, in general, better than the image modality for text-heavy datasets, i.e., where most page content is text. Although for DC10k, where many documents contain visual elements like tables and charts, image modality provides better retrieval accuracy than text, which makes sense.
Finally, we observe that the retrieval pipeline composed of the smaller models \textit{Nemotron-3.5-
Embed-1B} (for candidates retrieval) + \textit{Nemotron-3.5-
Rerank-1B} can achieve better accuracy than the larger embedding model \textit{Nemotron-3.5-
Embed-8B} alone, for the three modalities. 

\begin{table}[htbp]
  \centering
  \footnotesize
  \setlength{\tabcolsep}{3pt}
  \renewcommand{\arraystretch}{1.10}
  \sisetup{
    table-format = 2.2,
    detect-weight = true
  }

  \begin{tabular*}{0.94\textwidth}{
    @{\extracolsep{\fill}}
    l l *{5}{S}
    @{}
  }
    \toprule
    Model
    & Modality
    & {Avg.}
    & {\makecell{ViDoRe v3.1\\Public}}
    & {\makecell{Korean\\ViDoRe}}
    & {\makecell{Chinese\\ViDoRe}}
    & {DC10k} \\
    \midrule

    \multirow{3}{*}{Nemotron-3.5-Embed-8B}
      & Image
      & 62.95 & 60.39 & 60.39 & 51.29 & 79.74 \\
      & Text
      & 66.76 & 60.65 & 65.34
      & \bfseries 65.86
      & 75.19 \\
      & Image + text
      & \bfseries 68.06
      & \bfseries 61.47
      & \bfseries 65.36
      & 65.33
      & \bfseries 80.10 \\

    \addlinespace[5pt]

    \multirow{3}{*}{Nemotron-3.5-Embed-1B}
      & Image
      & 60.80 & 58.02 & 56.08 & 50.23
      & \bfseries 78.88 \\
      & Text
      & 63.57 & 57.80 & 60.49 & 63.55 & 72.44 \\
      & Image + text
      & \bfseries 66.03
      & \bfseries 58.82
      & \bfseries 62.59
      & \bfseries 64.06
      & 78.66 \\

    \midrule

    \multirow{3}{*}{Nemotron-3.5-Rerank-1B}
      & Image
      & 66.79 & 63.50 & 62.20 & 55.71 & 85.74 \\
      & Text
      & 70.75 & 64.65 & 67.37 & 67.15 & 83.81 \\
      & Image + text
      & \bfseries 71.89
      & \bfseries 64.79
      & \bfseries 68.63
      & \bfseries 67.63
      & \bfseries 86.51 \\

    \addlinespace[5pt]

    \multirow{3}{*}{Nemotron-3.5-Rerank-8B}
      & Image
      & 71.34 & 67.22 & 69.34 & 61.16 & \bfseries 87.64 \\
      & Text
      & 73.46 & 66.89 & 71.04 & \bfseries 70.68 & 85.22 \\
      & Image + text
      & \bfseries 74.46
      & \bfseries 67.56
      & \bfseries 72.16
      & 70.59
      & 87.53 \\

    \bottomrule
  \end{tabular*}

  \caption{
    Retrieval and reranking performance by document input
    modality, measured by nDCG@10. Avg.\ is the mean across
    the four benchmarks. Rerankers reorder the top-50
    candidates from Nemotron-3.5-Embed-1B.
    \textbf{Bold} indicates the best modality for each model and column.
  }
  \label{tab:vdr_per_modality}
\end{table}

\subsection{Agentic Retrieval Evaluation}
\label{sec:agentic-evaluation}

\subsubsection{Pipeline and Experimental Setup}

We evaluate how embedding and reranking quality affects retrieval
accuracy and downstream agent inference cost. We use Nemotron 3 Ultra~\cite{nemotron3ultra} as the agent in a ReAct-based retrieval
harness~\cite{esfandiarpoor2026semanticsimilarityperformancecosts}, with the explicit
\texttt{think} tool disabled. The agent iteratively issues searches
through \texttt{retrieve(query, top\_k)}, inspects the returned
evidence, and refines its queries before submitting a ranked list
of documents through \texttt{final\_results}.

For embedding-only configurations, the retriever returns the top
10 documents directly to the agent. For configurations with
reranking, the retriever supplies the top 50 candidates, which
the reranker reorders to return the top 10 documents to the
agent. The agent therefore receives the same number of documents
per search in both settings.

We compare Nemotron embedding-only and embedding-plus-reranking configurations with BM25~\cite{bm25} and Qwen3-VL~\cite{qwen3vl} baselines. Evaluation covers ViDoRe v3.1 with combined text-and-image inputs, BRIGHT~\cite{bright} and BrowseComp-Plus~\cite{chen2025browsecompplusfairtransparentevaluation} with text-only inputs.

We measure retrieval quality using nDCG@10 and estimate agent
inference cost from cumulative prompt and completion tokens
across the full agent trajectory, using fixed reference rates
of \$5 per million prompt tokens and \$30 per million completion
tokens, without caching discounts. These rates provide a common
cost model rather than a measurement of Nemotron 3 Ultra serving
cost. Indexing, embedding inference, and reranking compute are
excluded. For both quality and cost, we report an equal-weight
mean of the three benchmark-level averages.

\subsubsection{Retrieval Quality and Agent Token Usage}

\begin{figure*}[ht]
  \centering
  \includegraphics[width=\textwidth]{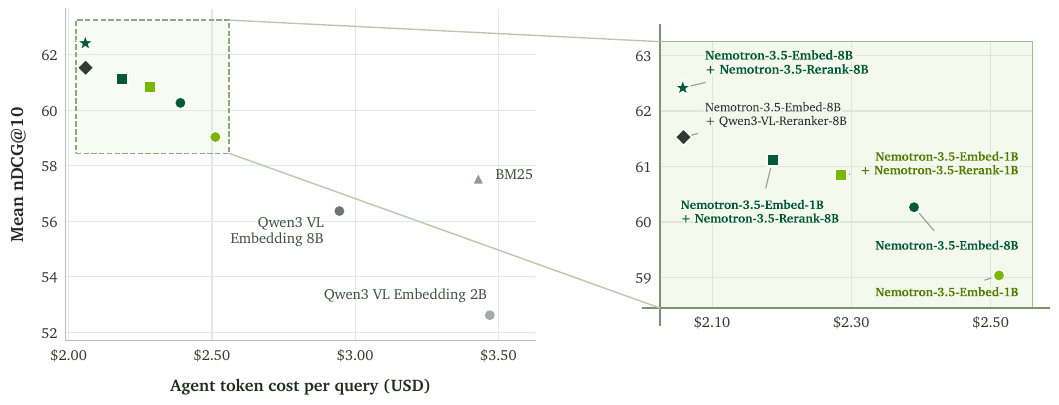}
  \caption{
    Agentic retrieval quality versus estimated agent LLM token cost per query, using Nemotron 3 Ultra as the agent.
    Both axes report equal-weight means across ViDoRe v3.1, BRIGHT, and BrowseComp-Plus. Higher nDCG@10 and lower cost are better. Adding rerankers improves retrieval quality while reducing downstream agent token cost for both embedding model sizes.
  }
  \label{fig:agentic-quality-cost}
\end{figure*}

Figure~\ref{fig:agentic-quality-cost} shows that stronger retrieval
and reranking improve the accuracy--cost tradeoff of agentic
search. Nemotron-3.5-Embed-8B paired with Nemotron-3.5-Rerank-8B
achieves the highest average nDCG@10 and lowest estimated agent
token cost among the evaluated configurations.

Adding Nemotron-3.5-Rerank-8B improves average nDCG@10 by
approximately 2.1 points on a 0--100 scale for both the 8B and
1B embedding models, while reducing estimated agent token cost
per query by approximately 14\% and 13\%, respectively.
With Nemotron-3.5-Embed-8B as the retriever, the Nemotron reranker
also achieves approximately 0.9 points higher nDCG@10 than
Qwen3-VL-Reranker-8B at a similar agent token cost.

The compact configuration also benefits from reranking. Adding Nemotron-3.5-Rerank-1B to Nemotron-3.5-Embed-1B improves average nDCG@10 by approximately 1.8 points and reduces estimated agent token cost by 9\%.

These results show that better retrieval can improve the final
document ranking while reducing downstream LLM token expenditure.
They are consistent with stronger retrieval components surfacing
useful evidence earlier and reducing the agent's need for
additional search and evidence inspection. Retrieval and reranking
quality therefore matter not only for standalone benchmark
accuracy, but also for the inference efficiency of the agentic
workflow they support.

\section{Vector Dimensionality and Quantization}
\label{sec:design_analysis}

%\subsection{Transfer of Data and Training Strategies Across Modalities}
%\null\par

%\subsection{Effects of Model Scale on Training Gains}
%\null\par

%\subsection{Interaction Between Retrieval and Reranking}

%\null\par

Vector storage requirements grow with the number of stored embeddings, their dimensionality, and the bits used to represent each dimension. Methods for reducing embedding dimensionality or numerical precision have attracted growing interest as ways to balance storage requirements and retrieval accuracy. Matryoshka Representation Learning (MRL)~\cite{kusupati2022matryoshka} supports truncation to smaller dimensions, while post-training embedding quantization~\cite{shakir2024quantization} represents output vectors at lower precision, such as INT8 or binary, to reduce storage requirements. We compare FP32, INT8, and binary embedding representations on ViDoRe v3.1~\cite{Vidore-V3} to examine the tradeoff between storage and retrieval accuracy, and evaluate how reranking can help recover accuracy lost through embedding quantization.

% Paper include; save as sections/embedding_output_precision_dimensionality.tex.
% Uses graphicx and the existing Vidore-V3 bibliography entry.
% Figure asset: figures/embedding_output_precision_dimensionality.pdf.
% Leave subsection numbering to the main paper.

\label{sec:embedding-output-precision}

We compare FP32, INT8 and binary embedding outputs on the eight public
domains of ViDoRe v3.1~\cite{Vidore-V3}, holding each model's checkpoint, preprocessing and
BF16 weights fixed. We use text queries and image+text documents. Query and
document embeddings use the same representation. Reduced-dimensional
embeddings retain the leading coordinates and are L2-normalized before
conversion; INT8 uses the same conversion across models and dimensions.\footnote{For a normalized component $x$, the INT8 code is $\min(255,\max(0,\lfloor512(x+1/4)\rfloor))-128$. Binary codes use one bit per coordinate, $\mathbf{1}[x\geq0]$. Ranking uses dot products of signed INT8 codes or ascending Hamming distance for binary. No post-conversion normalization is applied.}
Nemotron 3.5 Rerank 8B reranks each configuration's own top-50 candidates.
First-stage retrieval is exhaustive, with full-corpus relevance judgments.

\begin{figure*}[ht]
  \centering
  \includegraphics[width=\textwidth]{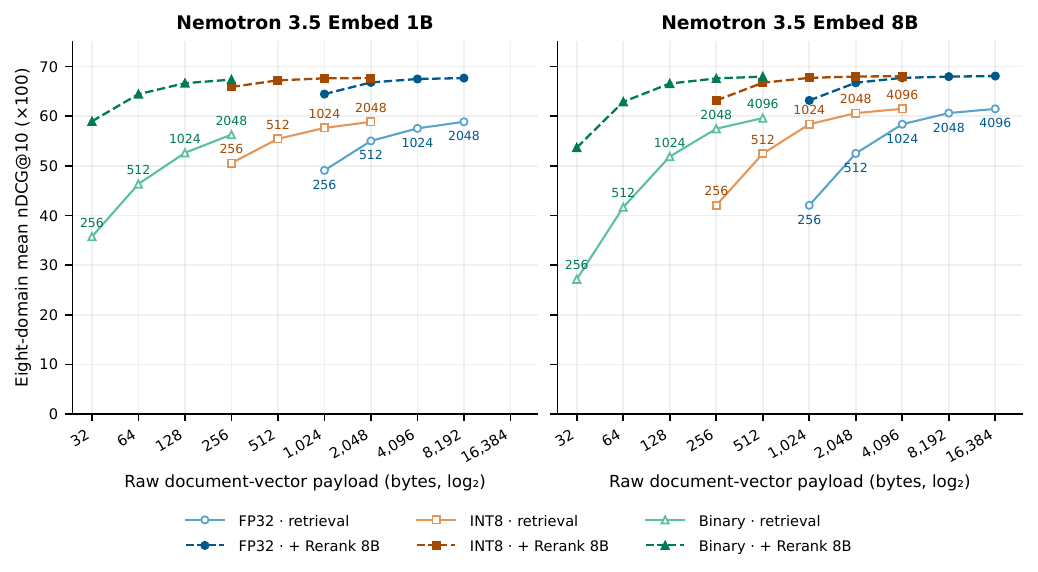}
  \caption{Embedding storage--accuracy tradeoffs: equal-domain mean nDCG@10
($\times100$) over eight public ViDoRe v3.1 domains. Solid curves with hollow
markers show retrieval; dashed curves with filled markers add Rerank 8B over
each configuration's own top-50. Labels on retrieval points give dimensions;
corresponding reranked points use the same dimensions. Full dimensions are
2,048 for 1B and 4,096 for 8B. All 27 configurations are shown. For $d$ coordinates, FP32, INT8 and binary require
$4d$, $d$ and $d/8$ bytes per document vector, respectively, excluding index
overhead, model weights and working memory. Reranking inference cost is not shown.}
\label{fig:embedding-output-precision}\end{figure*}

Figure~\ref{fig:embedding-output-precision} reports equal-domain mean nDCG@10 on a
0--100 scale. At full dimensionality, INT8 reduces vector storage by
$4\times$ relative to the same model's FP32 outputs, with retrieval score
changes below 0.02 points.
Binary reduces storage by $32\times$; the 1B retrieval gap narrows from
2.58 points to 0.31 after reranking, and the 8B gap from 1.86 to 0.12.
All reported gaps use this ablation's full-dimensional FP32 baseline at the
corresponding retrieval or reranking stage.

Precision and dimensionality should be chosen jointly. At the same storage cost
of 512 bytes per document vector, the 8B model's full-dimensional binary
embeddings reach reranked nDCG@10 of
67.97, versus 66.74 for 512D INT8. More aggressive compression leaves larger
residual losses. After reranking, 256D binary trails the corresponding
full-dimensional FP32 pipelines by 8.71 points for 1B and 14.41 points for 8B.
Reranking mitigates compression loss but cannot recover relevant pages
excluded from the top-50.

\null\par

%\subsection{From Retrieval Benchmarks to Agentic Task Performance}
%\null\par

%\subsection{Quality Retention Under Distillation}
%\null\par

%\subsection{For which domains or types of questions does the image+text modality improve accuracy more compared to text-only or image-only modality}
%\null\par

%\subsection{MRL vs No-MRL  results for Nemotron-3 Embed}
%\null\par

\section{Conclusion}
\label{sec:limitations_and_conclusion}

In this work, we introduce the Nemotron 3 and 3.5 Retriever families of open, commercially available models, comprising Nemotron 3 Embed and Nemotron 3.5 Embed and Rerank, each available in 1B and 8B sizes.

These models achieve state-of-the-art performance on leading retrieval benchmarks: Nemotron-3-Embed-8B ranked first on the RTEB leaderboard, Nemotron-3.5-Embed-8B ranked first among single-vector retrieval models on the ViDoRe v3 leaderboard, and Nemotron-3.5-Rerank-8B ranked first on the ViDoRe v3.1 reranking leaderboard, as of November 30, 2026.

Together, these models power enterprise agentic RAG through high-quality multimodal retrieval across complex knowledge sources. This performance is enabled by adapting the strong Ministral-3-3B and Ministral-3-8B foundation models into bidirectional encoders and training them on diverse multimodal data using retrieval-aware pruning and distillation. Promising directions might include using domain-specific or multiple teachers for distillation and exploring how the choice of teacher interacts with the training objectives. Our pruning decisions rely on text retrieval signals; incorporating visual retrieval signals into the architecture search process could further improve compact models for multimodal retrieval.

\clearpage
\bibliographystyle{unsrt}
\bibliography{bibliography}

\clearpage
\appendix
\section{Appendix}
\label{app:evaluation}

\subsection{Training Hyperparameters}
\label{app:training-hyperparameters}

\begin{table*}[h]
    \centering
    \small
    \setlength{\tabcolsep}{5pt}
    \resizebox{\linewidth}{!}{%
    \begin{tabular}{lccccc}
        \toprule
        & \multicolumn{2}{c}{Nemotron-3-Embed-8B}
        & \shortstack{Nemotron-3.5-\\Embed-8B}
        & \multicolumn{2}{c}{Nemotron-3.5-Rerank-8B} \\
        \cmidrule(lr){2-3} \cmidrule(lr){4-4} \cmidrule(lr){5-6}
        Setting & Pretraining & Fine-tuning & Fine-tuning
            & Pretraining & Fine-tuning \\
        \midrule
        Optimizer & AdamW & AdamW & AdamW & AdamW & AdamW \\
        Peak learning rate
            & $5\times10^{-6}$ & $2\times10^{-6}$ & $2\times10^{-6}$
            & $2.5\times10^{-6}$ & $2.5\times10^{-6}$ \\
        Weight decay & 0.01 & 0.01 & 0.01 & 0.01 & 0.01 \\
        Global batch size (queries) & 1,024 & 128 & 128 & 1,024 & 256 \\
        Positive documents per query & 1 & 1 & 1 & 1 & 1 \\
        Sampled hard negatives per query & 2 & 4 & 4 & 2 & 3 \\
        In-batch negatives & Yes & No & No & No & No \\
        Temperature $\tau$ & 0.02 & 0.02 & 0.02 & 0.1 & 0.1 \\
        Maximum length & 512 & 1,024 & 3,072 & 1,024 & 4,096 \\
        Warmup steps & 50 & 100 & 100 & 200 & 200 \\
        Learning-rate decay & Cosine & Cosine & Cosine & Cosine & Cosine \\
        Epochs & 1 & 1 & 1 & 1 & 1 \\
        Model precision & BF16 & BF16 & BF16 & BF16 & BF16 \\
        \bottomrule
    \end{tabular}%
    }
    \caption{
        Representative training settings for Nemotron-3-Embed-8B, Nemotron-3.5-Embed-8B, and Nemotron-3.5-Rerank-8B models.
    }
    \label{tab:text-embedding-training}
\end{table*}

\subsection{Evaluation Results}

\begin{sidewaystable}[p]
  \centering
  \footnotesize
  \setlength{\tabcolsep}{2pt}
  \renewcommand{\arraystretch}{1.18}

  \resizebox{\textheight}{!}{%
    \begin{tabular}{@{} l *{17}{r} *{13}{r} @{}}
      \toprule
      & \multicolumn{17}{c}{Public tasks}
      & \multicolumn{13}{c}{Private tasks} \\
      \cmidrule(lr){2-18}
      \cmidrule(l){19-31}

      Model
      & \rotatebox{-90}{AILACasedocs}
      & \rotatebox{-90}{AILAStatutes}
      & \rotatebox{-90}{AppsRetrieval}
      & \rotatebox{-90}{ChatDoctorRetrieval}
      & \rotatebox{-90}{CUREv1}
      & \rotatebox{-90}{DS1000Retrieval}
      & \rotatebox{-90}{FinanceBenchRetrieval}
      & \rotatebox{-90}{FinQARetrieval}
      & \rotatebox{-90}{FreshStackRetrieval}
      & \rotatebox{-90}{HC3FinanceRetrieval}
      & \rotatebox{-90}{HumanEvalRetrieval}
      & \rotatebox{-90}{LegalQuAD}
      & \rotatebox{-90}{LegalSummarization}
      & \rotatebox{-90}{MBPPRetrieval}
      & \rotatebox{-90}{MIRACLRetrievalHardNegatives}
      & \rotatebox{-90}{SWEbenchCodeRetrieval}
      & \rotatebox{-90}{WikiSQLRetrieval}
      & \rotatebox{-90}{Code1Retrieval}
      & \rotatebox{-90}{EnglishFinance1Retrieval}
      & \rotatebox{-90}{EnglishFinance2Retrieval}
      & \rotatebox{-90}{EnglishFinance3Retrieval}
      & \rotatebox{-90}{EnglishFinance4Retrieval}
      & \rotatebox{-90}{EnglishHealthcare1Retrieval}
      & \rotatebox{-90}{French1Retrieval}
      & \rotatebox{-90}{FrenchLegal1Retrieval}
      & \rotatebox{-90}{German1Retrieval}
      & \rotatebox{-90}{GermanHealthcare1Retrieval}
      & \rotatebox{-90}{GermanLegal1Retrieval}
      & \rotatebox{-90}{JapaneseCode1Retrieval}
      & \rotatebox{-90}{JapaneseLegal1Retrieval} \\
      \midrule

      Nemotron-3/3.5-Embed-8B
      & 49.42 & 58.26 & 95.92 & 76.90
      & 65.49 & 76.46 & 95.27 & 88.71
      & 48.53 & 79.81 & 100.00 & 77.18
      & 76.66 & 95.60 & 71.71 & 12.21 & 99.50
      & 95.52 & 87.21 & 91.19 & 85.56
      & 60.45 & 71.30 & 90.03 & 96.39
      & 98.00 & 88.48 & 77.65 & 86.72 & 91.17 \\

      Nemotron-3/3.5-Embed-1B
      & 43.28 & 56.66 & 85.57 & 68.08
      & 58.12 & 65.07 & 85.09 & 82.48
      & 41.73 & 64.50 & 98.86 & 73.15
      & 72.77 & 94.94 & 68.70 & 8.22 & 99.03
      & 93.65 & 85.28 & 85.32 & 74.93
      & 53.43 & 67.19 & 88.75 & 94.57
      & 96.46 & 78.10 & 74.90 & 81.45 & 85.40 \\

      \midrule

      Octen-Embedding-8B
      & 65.41 & 93.13 & 92.21 & 73.21
      & 62.50 & 71.03 & 94.59 & 78.92
      & 57.76 & 76.05 & 99.77 & 74.05
      & 77.73 & 93.64 & 63.60 & 8.56 & 98.92
      & 93.80 & 79.67 & 81.58 & 80.00
      & 55.40 & 65.30 & 86.04 & 93.75
      & 97.44 & 87.73 & 69.76 & 83.07 & 86.89 \\

      voyage-4-large (2048) \\ (evolved prompts)
      & 47.94 & 56.13 & 97.46 & 77.62
      & 70.43 & 71.52 & 94.04 & 89.33
      & 52.42 & 78.67 & 100.00 & 76.92
      & 79.66 & 96.33 & 67.58 & 13.13 & 99.14
      & -- & -- & -- & --
      & -- & -- & -- & --
      & -- & -- & -- & -- & -- \\

      voyage-4-large (2048)
      & 47.49 & 50.29 & 97.29 & 77.22
      & 67.82 & 71.29 & 93.16 & 88.97
      & 50.79 & 77.39 & 99.36 & 74.96
      & 78.46 & 96.08 & 63.15 & 13.13 & 96.63
      & 94.52 & 84.28 & 91.37 & 83.61
      & 62.41 & 68.28 & 86.53 & 94.26
      & 97.97 & 91.23 & 75.82 & 86.26 & 86.45 \\

      Qwen3-Embedding-8B
      & 46.32 & 85.09 & 91.07 & 73.22
      & 60.85 & 67.61 & 82.75 & 63.43
      & 43.02 & 71.91 & 99.22 & 66.85
      & 70.74 & 92.07 & 70.58 & 9.63 & 84.86
      & 93.80 & 75.38 & 64.95 & 78.06
      & 55.38 & 63.54 & 86.75 & 89.59
      & 96.97 & 87.62 & 69.77 & 78.77 & 78.41 \\

      Qwen3-Embedding-4B
      & 39.83 & 81.19 & 89.18 & 71.42
      & 56.86 & 63.62 & 77.14 & 63.44
      & 43.30 & 68.66 & 98.12 & 66.59
      & 66.39 & 91.44 & 69.49 & 8.74 & 84.74
      & 93.08 & 76.42 & 63.44 & 75.13
      & 52.22 & 63.24 & 85.63 & 85.81
      & 96.52 & 84.80 & 70.47 & 75.54 & 80.07 \\

      Qwen3-Embedding-0.6B
      & 34.47 & 79.02 & 75.34 & 62.12
      & 46.05 & 60.47 & 74.01 & 57.32
      & 37.63 & 54.48 & 94.28 & 52.50
      & 62.30 & 88.20 & 61.23 & 5.75 & 92.58
      & 92.52 & 72.14 & 56.83 & 65.62
      & 48.03 & 58.95 & 84.50 & 73.41
      & 95.34 & 71.35 & 61.80 & 70.56 & 74.14 \\

      EmbeddingGemma-300M
      & 32.77 & 37.37 & 84.39 & 63.38
      & 57.16 & 56.98 & 77.87 & 54.61
      & 30.36 & 59.86 & 98.98 & 60.37
      & 68.50 & 88.32 & 66.20 & 6.98 & 91.47
      & -- & -- & -- & --
      & -- & -- & -- & --
      & -- & -- & -- & -- & -- \\

      \bottomrule
    \end{tabular}%
  }

  \caption{
    Per-task nDCG@10 scores for nine embedding models
    on 17 public and 13 private RTEB tasks.
    A dash indicates an unavailable score.
    Both voyage-4-large variants use 2048-dimensional
    embeddings; evolved prompts are enabled only for
    the explicitly labeled variant.
  }
  \label{tab:rteb-per-task}
\end{sidewaystable}

% Put per-task benchmark tables here.

%\subsection{Efficiency and Accuracy Tradeoffs}

%\subsubsection{NVFP4 Quantized Embedding Models}

%\subsubsection{INT8 vs. Binary Output Embeddings}

%\subsubsection{Slicing vs. MRL}

\end{document}